\documentclass[12pt,a4paper]{article}
\usepackage[a4paper,margin=25mm]{geometry}
\usepackage[T1]{fontenc}
\usepackage{graphicx}
\usepackage{amsmath,amssymb}
\usepackage{newtxtext,newtxmath}
\usepackage{xcolor}
\usepackage{url}
\usepackage{pifont}
\usepackage[super,numbers,sort&compress]{natbib}

\usepackage{setspace}
\usepackage[mathlines]{lineno}
\usepackage{caption}
\usepackage{titlesec}
\usepackage[hidelinks]{hyperref}
\setcitestyle{super,open={},close={},citesep={,}}
\titleformat{\section}{\normalfont\large\bfseries}{}{0pt}{}
\titleformat{\subsection}{\normalfont\normalsize\bfseries}{}{0pt}{}
\titleformat{\subsubsection}{\normalfont\normalsize\itshape}{}{0pt}{}
\renewenvironment{abstract}{\par\noindent\begingroup\bfseries}{\par\endgroup\medskip}
\makeatletter
\renewcommand{\maketitle}{\begin{center}{\Large\bfseries\@title\par}\ifx\@author\@empty\else\medskip{\normalsize\@author\par}\fi
  \end{center}\medskip}
\makeatother
\newcommand{\scititle}{Fully autonomous long-horizon robotic in vivo surgery enabled by structural priors and embodied foundation model}
\begin{document}
\title{\scititle}

 \author{\parbox{\linewidth}{\raggedright\setstretch{1}\sffamily\bfseries
    \fontsize{10.5}{13}\selectfont
    Yanran~Wei\textsuperscript{1,*},
    Fan~Qiao\textsuperscript{1,*},
    Shuo~Zhang\textsuperscript{1},
    Weiping~Liu\textsuperscript{2},
    Qi~Yao\textsuperscript{1},
    Xiaoliu~Ding\textsuperscript{2},
    Yongnan~Ji\textsuperscript{3},
    Meng~Guo\textsuperscript{1},
    Xiaoyu~Guo\textsuperscript{4},
    Jiayin~Wang\textsuperscript{2\,\ding{41}},
    Ren~Zhao\textsuperscript{5},
    Chao~He\textsuperscript{2} \&
    Zhongkui~Li\textsuperscript{1\,\ding{41}}}}
\maketitle

\begingroup
\renewcommand{\thefootnote}{}
\footnotetext{\sffamily\fontsize{8}{10}\selectfont
  \textsuperscript{1}School of Advanced Manufacturing and Robotics,
  Peking University, Beijing, China.
  \textsuperscript{2}Shanghai MicroPort MedBot (Group) Co., Ltd., Shanghai, China.
  \textsuperscript{3}NVIDIA, China.
  \textsuperscript{4}Department of Mechanical Engineering,
  City University of Hong Kong, Hong Kong, China.
  \textsuperscript{5}Ruijin Hospital, Shanghai, China.
  \textsuperscript{*}These authors contributed equally: Yanran Wei, Fan Qiao.
  \ding{41}\,e-mail: wangjy@microport.com; zhongkli@pku.edu.cn}
\endgroup

% \linenumbers
\begin{abstract}
Embodied foundation models have enabled robots to acquire versatile surgical skills\cite{Kim2025SRTH, Long2025Embodied}.
However, deploying these models for long-horizon in vivo surgery remains challenging, as respiratory motion and anatomical variation amplify intraoperative uncertainty and in vivo data are scarce owing to high costs and ethical constraints.
Here we present SharpSurg, the first foundation-model-based surgical system to autonomously conduct long-horizon in vivo laparoscopic workflows on a commercial Toumai multi-arm surgical robot. 
The system integrates a trustworthy task planner guided by surgical structural priors, a confidence-quantification-based anomaly management module for diagnosis and recovery, and a phase-conditioned vision--language--action model to execute surgical skills adapting to respiratory motion directly from laparoscopic observations.
With in vivo data comprising less than $2\%$ of the training set, SharpSurg successfully completed 25-subtask cholecystectomy workflows in all three unseen live pigs.
It resolved all 41 intraoperative anomalies without continuous supervision, autonomously recovering from 36 execution anomalies and proactively requesting surgeon takeover for five events requiring human intervention.
Rather than acting blindly under low confidence, SharpSurg recognizes when to proceed on its own and when to seek assistance.
SharpSurg generated respiration-synchronized motion patterns matching human demonstrations (speed correlation $r = 0.925$) while improving operational consistency by $56\%$ compared with an expert surgeon.
These results show that foundation models guided by structural priors offer a promising path toward greater surgical autonomy.
\end{abstract}

\section*{Introduction}

Clinical robot-assisted surgery still relies predominantly on continuous surgeon teleoperation\cite{Lee2024Levels,Ciuti2025RoboticSurgery}.
Offloading repetitive, prolonged subtasks to autonomous systems can alleviate surgeons' cognitive load and ergonomic strain while improving operational consistency\cite{Yang2017MedicalAutonomy,Schmidgall2025Will}.
Although bespoke, task-specific systems have automated specialized interventions such as intestinal anastomosis and catheter or needle navigation\cite{Shademan2016Supervised,Saeidi2022STAR,Fagogenis2019HapticVision,Martin2020Colonoscopy,Kuntz2023NeedleSteering,Bian2026Autonomous}, their reliance on fluorescent markers, specialized imaging and procedure-specific geometric models or control rules limits portability across procedures\cite{Saeidi2022STAR,Yang2026TowardAutonomy}.
By contrast, learning-based visuomotor policies, and particularly embodied foundation models, enable robots to acquire versatile skills directly from demonstrations and generalize across objects, instructions and environments\cite{Zitkovich2023RT2,openvla-kim25c,Pi0.5-black25a,bjorck2025gr00t}, offering transformative potential toward generalizable surgical autonomy\cite{Schmidgall2024Foundation,Dupont2025GrandChallenges}.

Learning-based methods have made rapid progress across diverse surgical tasks.
Deep visual and multimodal models now support surgical scene understanding through procedure recognition\cite{Twinanda2017EndoNet,Czempiel2020TeCNO,Jin2021TMRNet,Liu2023SKiT,Yang2024Surgformer}, action-triplet detection\cite{Nwoye2022Rendezvous}, depth estimation\cite{cui2024surgicaldino}, video--language pretraining\cite{Yuan2024HecVL,Yuan2024PeskaVLP,Yang2026SurgVISTA} and intraoperative copilots\cite{Bogaert2026RARPCopilot,Gao2026ExpertiseTransfer}.
For robot control, reinforcement and imitation learning have progressed from benchtop skill automation\cite{Huang2023DEX,Fu2024CrossTask,Kim2025SRTH} to generalized single-task autonomy in laparoscopic surgery, executing assistive skills such as tissue retraction, gauze picking and vessel clipping in vivo\cite{Long2025Embodied,Mazza2026SupervisedMoE}.
Most recently, hierarchical language-conditioned imitation learning (SRT-H) coordinated multi-step clipping and cutting workflows on ex vivo porcine gallbladders\cite{Kim2025SRTH}.
Despite these milestones, long-horizon autonomous surgery in vivo remains unresolved: unlike static, isolated ex vivo specimens in controlled settings, in vivo surgery takes place on continuously deforming tissue driven by respiration alongside pronounced anatomical variation, where misplaced instrument contact risks irreversible injury\cite{Dupont2025GrandChallenges,Yang2026TowardAutonomy}.

Deploying embodied foundation models in this dynamic in vivo setting poses fundamental challenges across both skill execution and task planning, compounded by the scarcity of in vivo data owing to high costs and ethical constraints\cite{Kim2025SRTH,Hansen2026ImitateCholec}.
With limited in vivo demonstrations, standard learning-based policies struggle to adapt to respiratory motion\cite{Schmidgall2024Foundation,Long2025Embodied}, risking unintended tissue contact.
Meanwhile, limited training sets cannot span pronounced anatomical variation; compounded by unexpected intraoperative anomalies\cite{Dupont2025GrandChallenges}, this gap amplifies model uncertainty in task planning.
Without calibrated confidence quantification\cite{Angelopoulos2022CP,Gu2025SAFE,Sangalli2025Conformal,Zhang2026TRUECAM}, such uncertainty can trigger task misjudgement and erroneous actions.
Overcoming these challenges requires integrating a surgical foundation model that adapts data-efficiently to respiratory motion with trustworthy task planning and closed-loop anomaly management.

\begin{figure}[p]
\centering
\includegraphics[width=\textwidth]{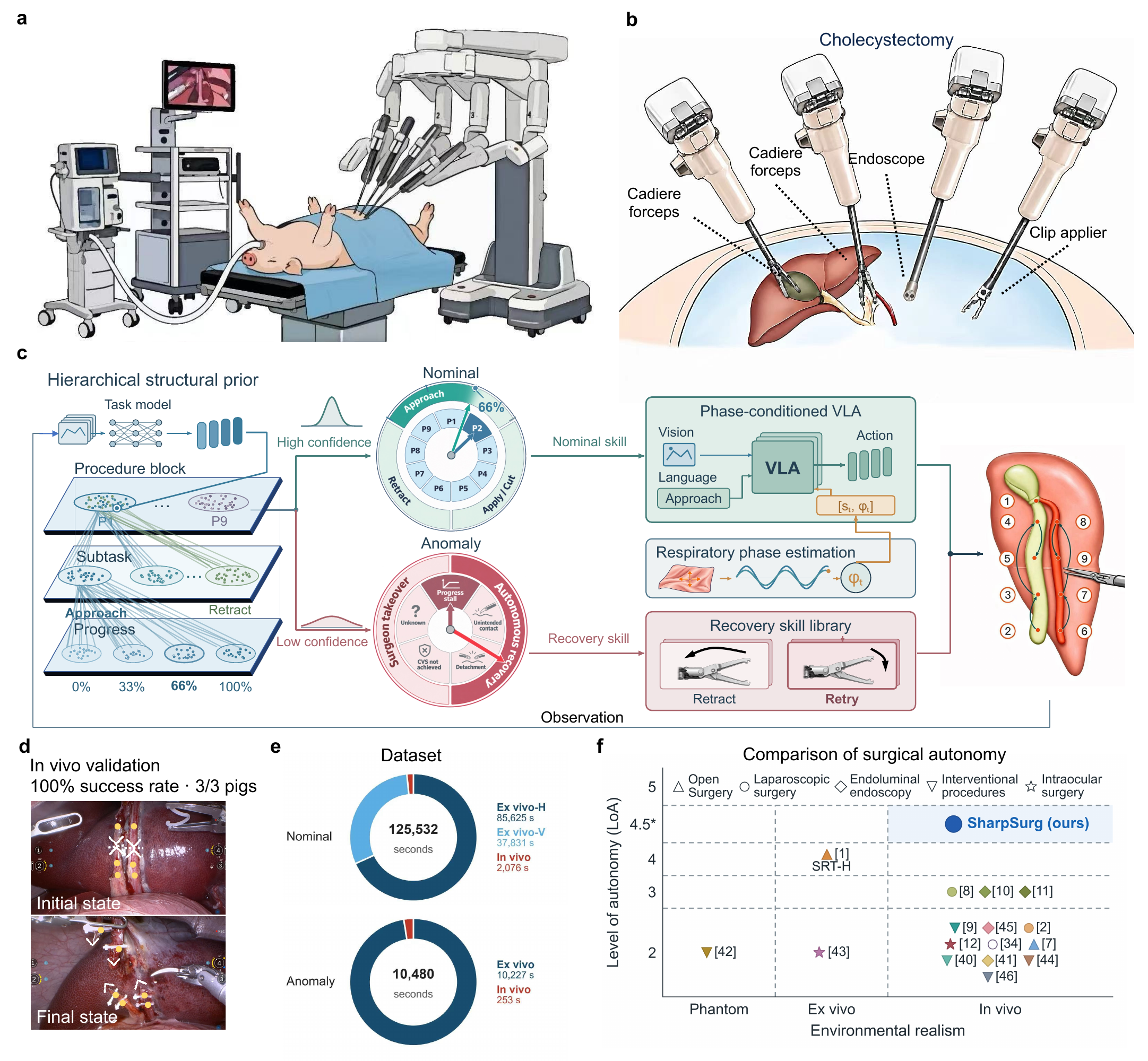}
\caption{\textbf{Overview of the SharpSurg autonomous surgical system.}
\textbf{a}, Experimental setup for autonomous surgery in live pigs using the Toumai robot.
\textbf{b}, Instrument configuration for the cholecystectomy workflow.
\textbf{c}, System architecture integrating hierarchical task planning, respiratory-phase-conditioned skill execution and anomaly management.
\textbf{d}, SharpSurg demonstrating autonomous surgical capabilities in live pigs, with representative initial and final endoscopic views (Supplementary Video~\ref{video:in_vivo}). The system achieved a 100\% success rate across three pigs (3/3).
\textbf{e}, Composition of the nominal-execution and anomaly datasets collected from ex vivo porcine tissues and live pigs (Extended Data Fig.~\ref{fig:ed_datasets}). Ex vivo-H and Ex vivo-V denote horizontally and vertically positioned specimens, respectively.
\textbf{f}, Comparison of surgical robotic systems by autonomy level\cite{Yang2017MedicalAutonomy} and environmental realism, highlighting SharpSurg's higher level of autonomy (LoA) in vivo relative to the other systems shown\cite{Shademan2016Supervised,Fagogenis2019HapticVision,chen_deep_2020,Martin2020Colonoscopy,Saeidi2022STAR,Kuntz2023NeedleSteering,zhang_ai_2024,du_active_2025,zhang_deep_2025,Kim2025SRTH,Long2025Embodied,hu_ai-driven_2026,Mattille2026MinimallyInvasive,Bian2026Autonomous,Mazza2026SupervisedMoE,wang_synthetic_2026}. The asterisk ($^\ast$) denotes an intermediate autonomy regime between LoA~4 and LoA~5, in which nominal execution and routine recovery proceed without continuous surgeon supervision and human intervention is requested only upon unmet prerequisites or unknown anomalies.}
\label{overview}
\end{figure}

Here we present SharpSurg, the first foundation-model-based surgical system to autonomously conduct long-horizon in vivo cholecystectomy workflows (Fig.~\ref{overview}).
Across interdependent steps, SharpSurg combines learning-based scene understanding and hierarchical structural priors spanning procedure blocks, subtasks and execution progress into a trustworthy task planner (Fig.~\ref{overview}c).
From endoscopic observations, the planner advances to the next subtask only when estimated progress indicates completion and conformal-calibrated confidence confirms consistency with the active procedure block.
Within each authorized subtask, a respiratory-phase-conditioned vision--language--action policy (P-VLA), built on the GR00T N1.5 foundation model, adapts instrument control to respiratory phase estimated directly from endoscopic soft-tissue motion, without external sensors.
Whenever an observation fails the confidence criterion or subtask progress stalls, SharpSurg initiates anomaly diagnosis and invokes either an autonomous recovery skill or surgeon takeover.

We evaluated SharpSurg on a 25-subtask cholecystectomy workflow in three unseen live pigs.
Trained with in vivo-targeted ex vivo augmentations and a training set comprising less than $2\%$ in vivo data, SharpSurg successfully completed the full workflow in all three animals, totalling 27 procedure blocks and 75 subtasks (Fig.~\ref{overview}d and Supplementary Video~\ref{video:in_vivo}).
Across these trials, SharpSurg detected and resolved all 41 intraoperative anomalies without continuous supervision, autonomously recovering from all 36 execution anomalies and proactively requesting surgeon takeover for the remaining five prerequisite or unknown events.
This reflects a key capability for high-level autonomy: knowing which situations to handle on its own and when to seek surgeon assistance, rather than acting blindly under low confidence.
In streaming evaluations on unseen in vivo subtask recordings, incorporating the progress criterion improved the valid transition rate by $43.9\%$, preventing premature advancement.
Guided by online respiratory phase estimates, P-VLA generated respiration-synchronized hold-and-advance motion patterns matching human demonstrations while improving operational consistency by $56\%$ compared with an expert surgeon.
Evaluated by autonomy level~\cite{Yang2017MedicalAutonomy} and environmental realism, SharpSurg reaches an intermediate regime between Level 4 high autonomy and Level 5 full autonomy in vivo, advancing beyond prior multi-step ex vivo~\cite{Kim2025SRTH} and task-specific in vivo systems (Fig.~\ref{overview}f).
These results demonstrate that coupling embodied foundation models, structural priors and closed-loop anomaly management within a unified framework enables reliable, long-horizon autonomous surgery in living subjects.

\section*{Results}
\subsection*{System and study design}\label{sec:system_overview}\label{sec:closed_loop_architecture}
Deployed on a commercial Toumai multi-arm laparoscopic robot, SharpSurg coordinates an endoscope and wrist-camera-equipped surgical instruments to execute a long-horizon cholecystectomy workflow on breathing tissue in live pigs (Fig.~\ref{overview}a,b).
SharpSurg first verifies the critical view of safety (CVS), requesting surgeon-assisted dissection if unmet, and then autonomously executes a nine-block, 25-subtask cholecystectomy workflow (Fig.~\ref{overview}c and Supplementary Table~\ref{tab:supp_taxonomy}).
Following a single-subtask gallbladder-grasping block (Grab), the system performs three clipping blocks (each comprising Approach, Apply and Retract subtasks) and one cutting block (Approach, Cut and Retract) on the cystic duct, and repeats this four-block sequence on the cystic artery.
To train and calibrate SharpSurg across anatomical variation and respiratory motion, five surgeons collected multimodal recordings from 19 ex vivo porcine gallbladder--liver specimens and three live pigs, forming nominal and anomaly datasets (Fig.~\ref{overview}e and Extended Data Fig.~\ref{fig:ed_datasets}).
The nominal dataset comprises 20,541 episodes, totalling 34.9~h of recordings. Ex vivo recordings were acquired from horizontally positioned specimens (Ex vivo-H) and vertically supported specimens approximating in vivo organ orientation and viewing geometry (Ex vivo-V), complemented by 0.58~h of in vivo recordings (1.7\% of the nominal dataset) that capture respiratory motion and live tissue appearance.
A further 2.91~h of recordings spanning five intraoperative anomaly scenarios formed the anomaly dataset.

\begin{figure}[p]
\centering
\includegraphics[width=\textwidth,height=.73\textheight,keepaspectratio]{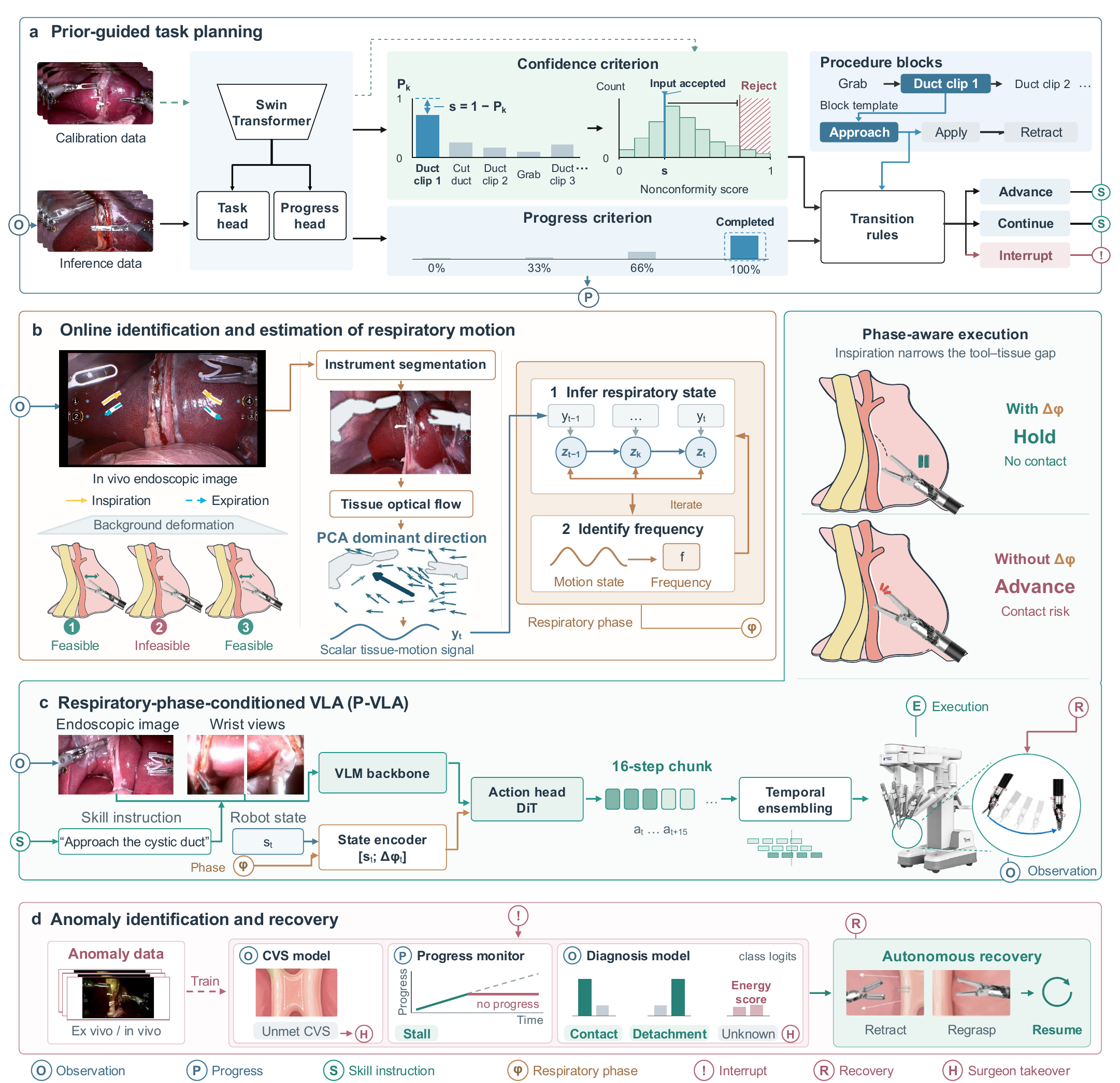}
\caption{\textbf{Closed-loop framework of SharpSurg.}
\textbf{a}, Task planning combines learning-based task recognition with prior-guided subtask planning, using progress and confidence criteria to determine whether to continue, advance or interrupt execution.
\textbf{b}, Online respiratory phase estimation derives phase information from endoscopic observations of tissue motion to enhance surgical skill execution.
\textbf{c}, The phase-conditioned vision--language--action policy (P-VLA) executes selected surgical skills while adapting to respiration-driven tissue deformation.
\textbf{d}, Anomaly management interrupts nominal execution, diagnoses events and selects autonomous recovery or surgeon takeover to safeguard surgical execution.}
\label{framework}
\end{figure}

Across this workflow, SharpSurg couples prior-guided task planning, respiratory-phase-conditioned skill execution and closed-loop anomaly management within a unified feedback architecture (Fig.~\ref{framework}). Rather than allowing an end-to-end policy to decide both how to move and when to advance, prior-guided task planning explicitly separates workflow progression from skill execution through hierarchical structural priors spanning procedure blocks, subtasks and progress (Fig.~\ref{overview}c). Procedure blocks segment the workflow into distinct surgical milestones (such as placing a clip), each comprising a template of ordered subtasks.
Each subtask binds a reusable skill to a specific instrument, anatomical target and objective.
Progress discretizes execution within each subtask into four ordered completion classes (0\%, 33\%, 66\% and 100\%) to determine when the subtask is complete.
From endoscopic observations, the task-recognition model jointly estimates the active subtask and its completion class, while aggregating subtask scores into procedure-block scores for conformal calibration against block-specific reference data. 
Guided by these structural priors, the planner authorizes advancement to the next subtask only when both the confidence criterion (conformal consistency with the active procedure block) and the progress criterion (100\% subtask completion) are satisfied; otherwise, it maintains the active subtask or transfers control to closed-loop anomaly management (Fig.~\ref{framework}a).

Within each active subtask, SharpSurg adapts low-level manipulation to living tissue motion via respiratory-phase-conditioned skill execution directly from visual feedback, without external respiratory sensors (Fig.~\ref{framework}b,c).
An online estimator masks out the instruments to extract soft-tissue motion from endoscopic optical flow (Extended Data Fig.~\ref{fig:ed_optical_flow_phase}), identifies the respiratory phase and appends the resulting phase change to the robot state for both model training and inference.
Conditioning on this phase-change-augmented state, synchronized endoscopic and wrist-camera images, and the assigned skill instruction, the GR00T-based P-VLA model predicts 16-step action chunks that are smoothed through temporal ensembling~\cite{Zhao-ACT-23} for real-time execution.

When intraoperative anomalies arise, SharpSurg transfers control to closed-loop anomaly management to safeguard surgical execution (Fig.~\ref{framework}d).
Whenever an observation fails the confidence criterion or subtask progress stalls, the module diagnoses the event through trained CVS and anomaly-classification models with energy-based unknown-event detection.
Frequently encountered execution anomalies are resolved autonomously: progress stalls invoke instrument retraction and retry, unintended tissue contact invokes retraction, and grasp detachment invokes regrasping.
For an unmet CVS prerequisite or an unknown event, the system proactively requests surgeon takeover.
After autonomous recovery or surgeon takeover, control returns to the planner to resume nominal execution once CVS is confirmed and the confidence criterion is again satisfied.

\subsection*{Execution of individual surgical skills}\label{sec:phase-aware-vla}

\begin{figure}[p]
\centering
\includegraphics[width=\textwidth,height=.65\textheight,keepaspectratio]{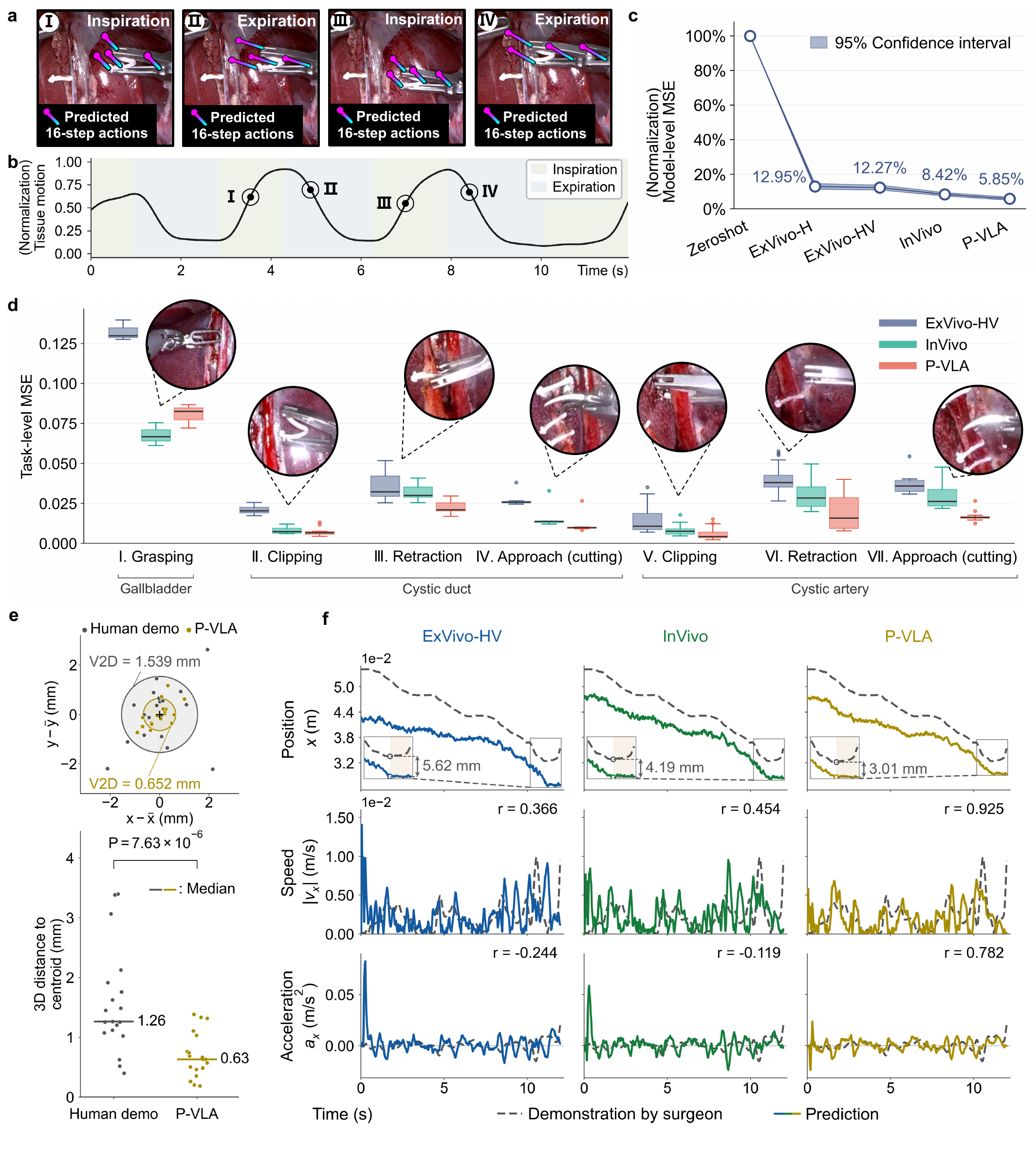}
\caption{\textbf{Evaluation of individual surgical-skill execution.}
\textbf{a}, Representative endoscopic observations from a held-out surgeon demonstration during inspiration (I, III) and expiration (II, IV), overlaid with the 16-step action chunks predicted by P-VLA at those frames.
\textbf{b}, Normalized tissue-motion trace and estimated respiratory intervals for the same demonstration; I--IV mark the time points shown in \textbf{a}.
\textbf{c}, Mean squared error (MSE) between predicted and demonstrated actions for the five policies, expressed as a percentage of the Zeroshot error. Symbols, means; shading, 95\% confidence intervals across $n=126$ held-out recordings.
\textbf{d}, MSE for each of the seven skills for the ExVivo-HV, InVivo and P-VLA policies. Centre lines, medians; boxes, interquartile range (IQR); whiskers, most extreme values within $1.5\times$IQR; points, outliers.
\textbf{e}, Endpoint consistency of P-VLA relative to the surgeon on the first Approach subtask. Top, endpoints of $n=19$ repeated surgeon demonstrations and the corresponding P-VLA predictions, each centred on its own group mean and projected onto the $x$--$y$ plane of the robot Cartesian frame; circles indicate the in-plane root-mean-square (RMS) radius (V2D) of each group. Bottom, three-dimensional distance of each endpoint from its group centroid; horizontal lines, medians.
\textbf{f}, Predicted kinematic profiles along the $x$ axis of the robot Cartesian frame for the ExVivo-HV, InVivo and P-VLA policies on the demonstration shown in \textbf{a},\textbf{b}, compared with the surgeon demonstration (dashed grey). $r$, Pearson correlation between policy and surgeon interval means across seven respiratory half-cycles. }
\label{fig:P-VLA}
\end{figure}

We first evaluated the execution of individual surgical skills by P-VLA offline on in vivo recordings from an unseen pig, using surgeon demonstrations as the reference (Fig.~\ref{fig:P-VLA}). Specifically, we assessed respiratory phase estimation, aggregate prediction accuracy, endpoint consistency and execution kinematics relative to human surgeons. To examine how training-data composition and respiratory phase conditioning influence skill execution, we compared P-VLA against four GR00T-based baselines\cite{bjorck2025gr00t}: the pretrained model without surgical fine-tuning (Zeroshot), and three policies fine-tuned on progressively expanded data, namely horizontal ex vivo data (ExVivo-H), horizontal and vertical ex vivo data (ExVivo-HV), and combined ex vivo and in vivo data (InVivo). P-VLA used the same training data as InVivo, differing only in receiving the change in respiratory phase as an additional input dimension.

Respiratory phase estimation was first examined on a representative Approach demonstration alongside the corresponding 16-step P-VLA action predictions (Fig.~\ref{fig:P-VLA}a,b). As respiration drove cyclic soft-tissue deformation, the phase estimation module extracted a normalized tissue-motion trace that resolved alternating inspiration and expiration intervals (Fig.~\ref{fig:P-VLA}b). Four representative visual observations spanning alternating respiratory phases (time points I--IV) were then fed into P-VLA to visualize its predicted 16-step action chunks (Fig.~\ref{fig:P-VLA}a). Under the same skill instruction, P-VLA predicted smaller, slower displacements during inspiration (I and III) and larger, faster advancements during expiration (II and IV), mirroring the surgeon's hold-and-advance behaviour within a single skill.

Aggregate prediction accuracy improved as the training data progressively expanded and more closely matched in vivo conditions (Fig.~\ref{fig:P-VLA}c,d).
Quantified as the mean squared error (MSE) between predicted and demonstrated actions and normalized to Zeroshot, ExVivo-H reduced the error to 12.95\% of the Zeroshot baseline, ExVivo-HV and InVivo lowered it to 12.27\% and 8.42\%, respectively, and P-VLA reached 5.85\%---even though in vivo demonstrations accounted for only a small fraction of the training data (Fig.~\ref{fig:P-VLA}c).
Across individual skills, adding in vivo data lowered the median MSE in all seven skills, most strongly for gallbladder grasping and for clipping and approach at the cystic duct, where the InVivo median was approximately 36--54\% of that of ExVivo-HV (Fig.~\ref{fig:P-VLA}d). Respiratory phase conditioning lowered the median further in six of the seven skills, with P-VLA medians 10.1--44.5\% below those of InVivo for clipping, retraction and approach at both the cystic duct and the cystic artery.

Endpoint consistency was then compared between P-VLA and the surgeon (Fig.~\ref{fig:P-VLA}e). An expert surgeon repeated the first Approach subtask 19 times under identical scene and task conditions, and each demonstration was replayed through P-VLA to obtain the corresponding predicted trajectory. To compare trial-to-trial dispersion, we centred the endpoints (the final position of each trajectory) of each group on their own mean and quantified dispersion as the root-mean-square (RMS) distance of the endpoints from the group centroid.
P-VLA endpoints were more tightly clustered than those of the surgeon, with an RMS distance of 0.79~mm (95\% confidence interval (CI), 0.59--0.93~mm) for P-VLA versus 1.79~mm (1.29--2.16~mm) for the surgeon. This corresponds to a 56\% reduction in RMS dispersion (2.27-fold reduction; 95\% CI, 1.78--2.89; $P=7.63\times10^{-6}$), and the median distance was likewise lower for P-VLA (0.63~mm versus 1.26~mm).
The difference was similar along all three axes (per-axis standard deviation, 0.46--0.47~mm versus 0.95--1.21~mm) and persisted after excluding the three most distant surgeon endpoints (1.68-fold). 
These results show that P-VLA executes surgical skills with higher operational consistency than the expert surgeon.

Execution kinematics relative to the surgeon further confirmed this respiration-synchronized hold-and-advance pattern across multiple respiratory cycles (Fig.~\ref{fig:P-VLA}f). On the same recording of the Approach task, we compared predicted position, speed and acceleration along the $x$ axis of the robot Cartesian frame against the reference and quantified their correlations. All three fine-tuned policies captured the demonstrated position trend, whereas P-VLA alone matched the alternating slow and fast speed intervals ($r=0.925$, compared with 0.454 and 0.366 for InVivo and ExVivo-HV). P-VLA also exhibited the smallest acceleration fluctuations and the highest acceleration correlation ($r=0.782$, compared with $-0.119$ and $-0.244$ for InVivo and ExVivo-HV, respectively), yielding smooth motion that closely resembled the surgeon's.
Collectively, these results show that in vivo data teach the policy where to move, whereas respiratory phase conditioning teaches it when to move.

\subsection*{Task planning in surgical workflows}\label{sec:task_recognition}\label{sec:safety-aware-task-planning}
\begin{figure}[p]
\centering
\includegraphics[width=0.77\textwidth]{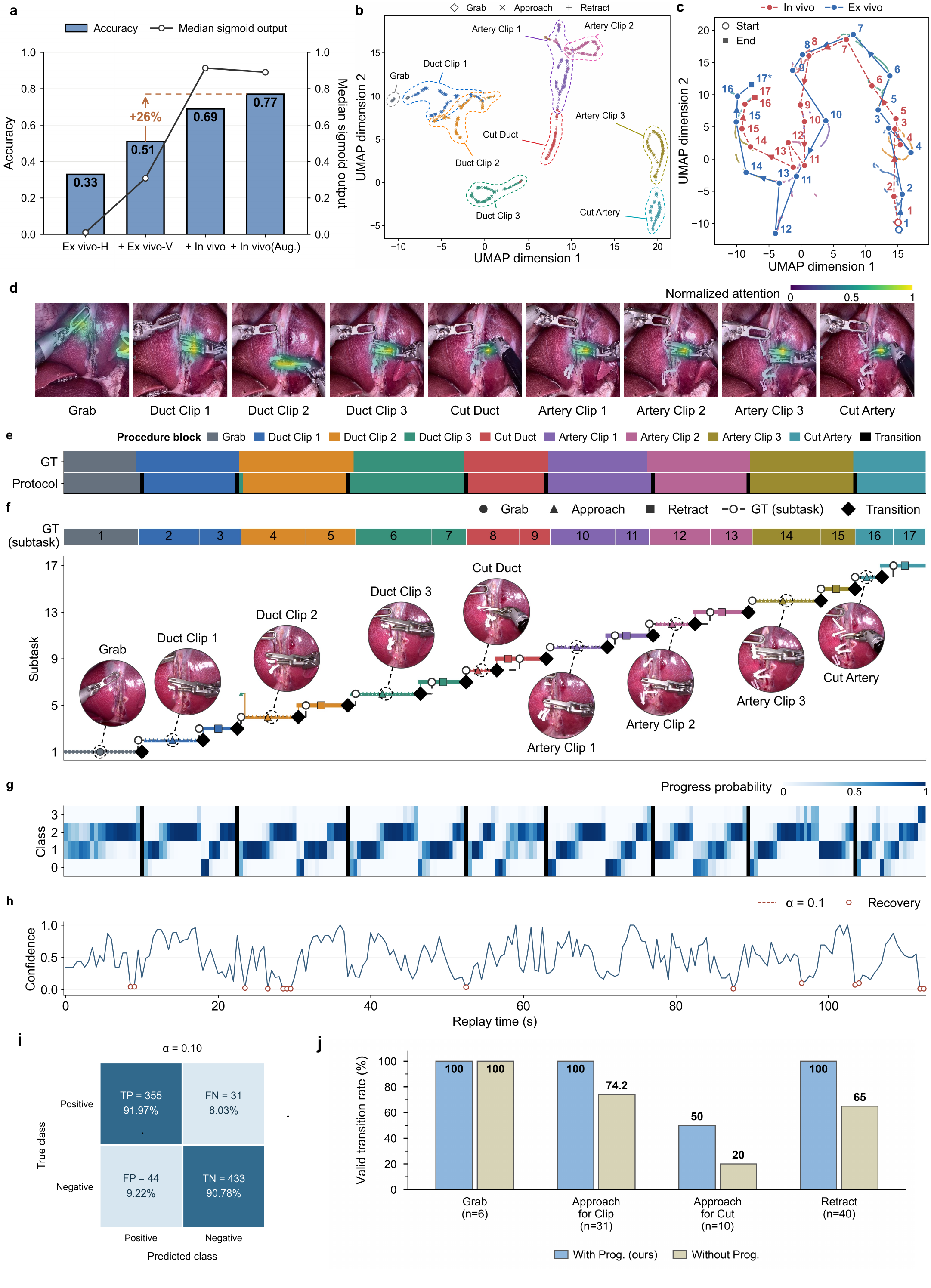}
\captionsetup{font={footnotesize,stretch=1}}
\caption{\textbf{Evaluation of long-horizon planning by SharpSurg.}
	\textbf{a}, Subtask-classification accuracy and median sigmoid output on held-out in vivo data across progressively expanded training datasets and in vivo-targeted augmentations, with accuracy reaching 77\% (a 26-percentage-point gain over ex vivo training alone).
	\textbf{b}, Uniform manifold approximation and projection (UMAP) of learned in vivo task-recognition features, coloured by procedure block, with symbols indicating Grab, Approach and Retract subtasks, showing distinct clustering by procedure block and subtask.
	\textbf{c}, Ordered, closely aligned ex vivo and in vivo workflow trajectories in UMAP space, with numbered markers indicating sequential subtasks.
	\textbf{d--h}, Continuous in vivo workflow replay across all nine procedure blocks from an unseen live pig.
	\textbf{d}, Representative attention maps overlaid on endoscopic frames across the nine blocks; colour indicates normalized attention.
	\textbf{e}, Ground-truth (GT) and planner-selected procedure-block sequences; black segments mark transitions to a new block.
	\textbf{f}, Planner-selected subtask sequence compared with GT subtask labels (upper colour band), with circular insets showing representative endoscopic views of each block.
	\textbf{g}, Predicted probabilities of the four subtask-progress classes (0--3, corresponding to 0\%, 33\%, 66\% and 100\% completion), progressing steadily to 100\% within each subtask.
	\textbf{h}, Calibrated confidence relative to the preset threshold ($\alpha=0.10$, dashed line); open circles mark recovery events.
	\textbf{i}, Confusion matrix for the confidence criterion at $\alpha=0.10$ across normal (positive) and anomalous (negative) inputs, showing a 91.97\% acceptance rate for normal observations (355/386) and a 90.78\% rejection rate for anomalous inputs (433/477).
	\textbf{j}, Valid transition rates with and without the progress criterion across 87 complete in vivo subtask recordings, grouped by primitive skill (sample sizes shown below each group), increasing the overall rate from 65.5\% to 94.3\%.}
\label{fig:dataset_augmentation}
\label{fig:task_planning_progress_eval}
\end{figure}

We next evaluated SharpSurg's ability to plan and coordinate individual surgical skills across a long-horizon in vivo workflow (Fig.~\ref{fig:task_planning_progress_eval}). 
Specifically, we assessed the task-recognition model and its learned representations, tested the prior-guided transition mechanism in continuous workflow replay, and separately validated the conformal confidence and progress criteria.

Task-recognition performance on unseen in vivo data improved consistently with expanded training data covering anatomical variation and in vivo-targeted augmentation bridging the domain gap between ex vivo and in vivo settings (Fig.~\ref{fig:dataset_augmentation}a).
Specifically, we compared four task-recognition models trained on progressively expanded ex vivo and in vivo datasets, all evaluated on the same held-out dataset from a separate live pig. Training on Ex vivo-H alone yielded a subtask-classification accuracy of 33\%, which rose to 51\% when Ex vivo-V was added. Incorporating 290 in vivo episodes further raised the accuracy to 69\%, and applying in vivo-targeted augmentations to the ex vivo images on top of this combined dataset increased the accuracy to 77\%.
Together, adding in vivo data ($<$ 2\% of the training set) and in vivo-targeted augmentations improved accuracy by 26 percentage points over extensive ex vivo training alone.
Across all nine procedure blocks, the final model achieved strong discriminative performance on unseen in vivo observations, with areas under the receiver operating characteristic curve (AUROC) of 0.937--0.999 and average precision (AP) of 0.844--0.998 (Extended Data Figs.~\ref{fig:ed_roc_procedures} and \ref{fig:ed_prc_procedures}).

Learned representations of in vivo observations formed distinct task clusters in feature space and followed a workflow trajectory closely aligned with ex vivo features (Fig.~\ref{fig:dataset_augmentation}b,c).
Specifically, uniform manifold approximation and projection (UMAP) revealed that unseen in vivo features clustered by procedure block, with constituent Grab, Approach and Retract subtasks forming distinct sub-clusters within each block (Fig.~\ref{fig:dataset_augmentation}b).
When ex vivo and in vivo features were projected into a shared UMAP space and representative observations were connected in workflow order, both domains followed ordered, closely aligned trajectories across successive subtasks rather than entangled trajectories, indicating that the model captures domain-consistent temporal structure across the workflow (Fig.~\ref{fig:dataset_augmentation}c).
Additional two- and three-dimensional feature projections using principal component analysis (PCA), t-distributed stochastic neighbour embedding (t-SNE) and UMAP are shown in Extended Data Fig.~\ref{fig:ed_feature_embeddings}.

In continuous workflow replay from an unseen live pig, SharpSurg's prior-guided transition mechanism accurately planned and coordinated the nine-block cholecystectomy (Fig.~\ref{fig:task_planning_progress_eval}d--h).
Specifically, we streamed endoscopic recordings from a complete nine-block in vivo workflow at 0.5~s intervals to emulate online intraoperative perception and evaluate every level of the planner's structural hierarchy, including procedure-block selection, subtask sequencing, progress estimation and confidence quantification.
Across all nine procedure blocks, attention maps consistently focused on the surgical instruments and active manipulation zones (Fig.~\ref{fig:task_planning_progress_eval}d).
Guided by these task-relevant visual cues, the planner-selected procedure blocks closely aligned with the ground-truth (GT) surgical workflow from initial gallbladder grasping through sequential clipping and cutting of the cystic duct and cystic artery (Fig.~\ref{fig:task_planning_progress_eval}e).
At the subtask level, the planner's outputs closely matched the GT sequence and stably maintained each active subtask between transitions (Fig.\ref{fig:task_planning_progress_eval}f), demonstrating that structural priors prevent the transient recognition fluctuations observed in prediction-only planning from disrupting skill execution (Extended Data Fig.\ref{fig:ed_transition_rules}).
Within each subtask, estimated progress advanced steadily from initiation (0\%) to completion (100\%), and the planner retained the active subtask until the progress criterion (100\% completion) was satisfied (Fig.~\ref{fig:task_planning_progress_eval}g).
In parallel, conformal confidence quantification continuously monitored the consistency between incoming endoscopic observations and the calibration distribution of the active procedure block; whenever calibrated confidence fell below the preset threshold (here, $\alpha=0.10$), the planner flagged the observation as an anomalous state and triggered a recovery event (Fig.~\ref{fig:task_planning_progress_eval}h). 
Together with ablations of the progress and confidence criteria (Extended Data Fig.~\ref{fig:ed_transition_rules}), these replay results demonstrate that SharpSurg's prior-guided transition mechanism enables reliable long-horizon planning across the entire in vivo cholecystectomy workflow.

The conformal confidence criterion was next evaluated statistically for anomaly discrimination across all procedure blocks using normal and anomalous observations (Fig.~\ref{fig:task_planning_progress_eval}i). At $\alpha=0.10$, the criterion achieved a 91.97\% acceptance rate for normal observations (355/386) and a 90.78\% rejection rate for anomalous inputs (433/477). 
This balanced discrimination supports fluent progression during nominal execution while effectively detecting anomalous states for downstream recovery.

The progress criterion was next evaluated in an ablation study of local subtask-transition decisions by streaming 87 previously unseen in vivo subtask recordings through the planner with and without this criterion, spanning Grab ($n=6$), Approach for Clip ($n=31$), Approach for Cut ($n=10$) and Retract ($n=40$) (Fig.~\ref{fig:task_planning_progress_eval}j). With valid transitions defined as a first transition command issued at $\ge$80\% annotated completion, incorporating the progress criterion increased the overall valid transition rate from 65.5\% (57/87) to 94.3\% (82/87), corresponding to a 43.9\% relative improvement. Across primitive skills, valid transition rates remained at 100\% for Grab, rose to 100\% for Approach for Clip (from 74.2\%) and Retract (from 65.0\%), and more than doubled for Approach for Cut (from 20.0\% to 50.0\%).
These gains show that identifying the active subtask alone cannot reliably establish when execution is complete owing to the lack of sharp visual boundaries between successive steps in continuous surgical manipulation, making explicit gating via the progress criterion essential to prevent premature advancement.

\subsection*{Autonomous long-horizon surgery in vivo}\label{sec:in_vivo_study_design}\label{sec:anomalies-and-recovery}
\begin{figure}[p]
\centering
\includegraphics[width=\textwidth,height=.70\textheight,keepaspectratio]{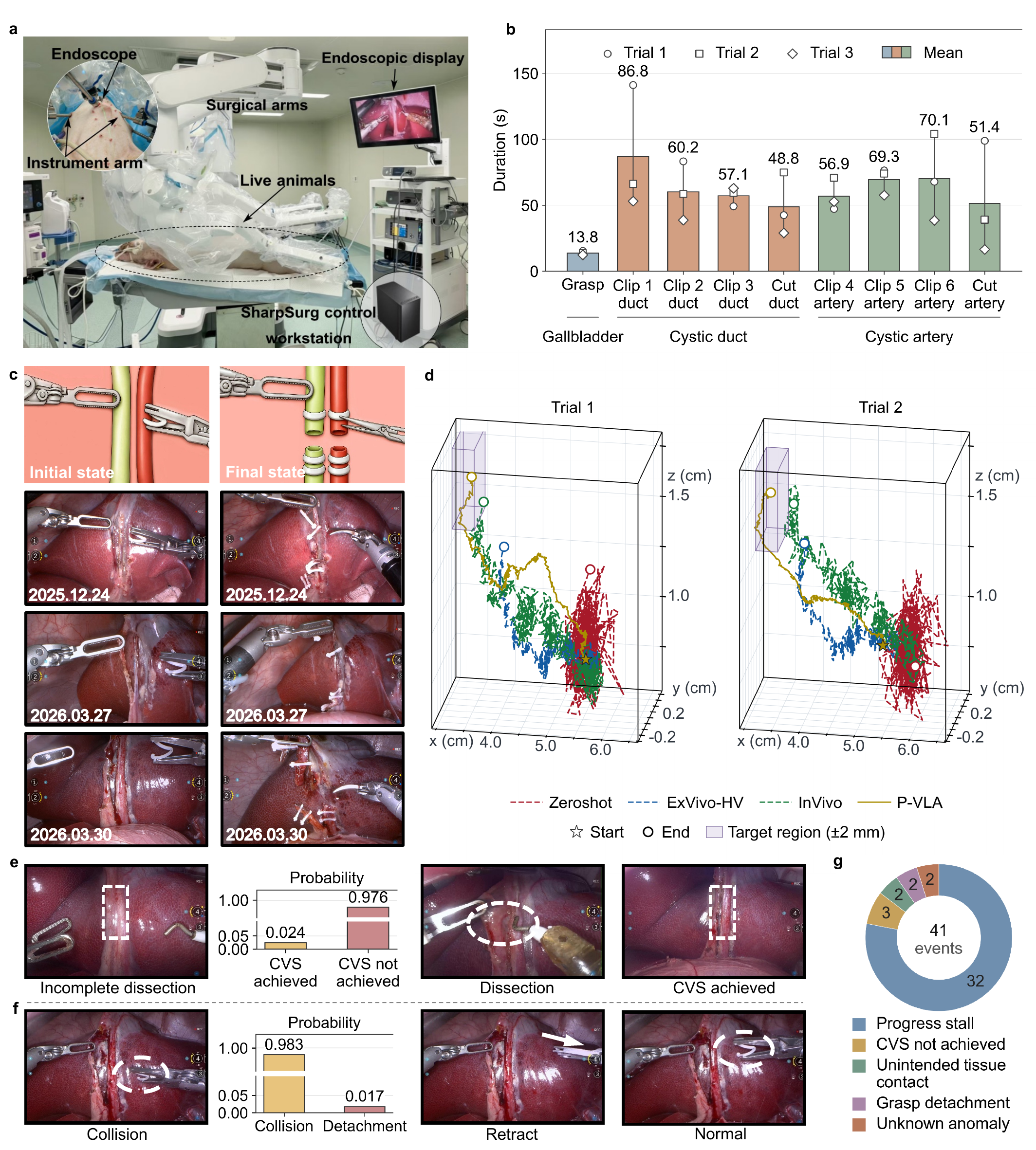}
\caption{\textbf{System-level evaluation of autonomous long-horizon surgery in vivo.}
	\textbf{a}, In vivo experimental setup showing the surgical robot, endoscope, endoscopic display and SharpSurg control workstation.
	\textbf{b}, Procedure-block durations for gallbladder grasping and successive clipping and cutting of the cystic duct and cystic artery. Bars show means, and symbols indicate individual trials ($n=3$, one per pig).
	\textbf{c}, Schematics illustrating the initial and final surgical states, with corresponding endoscopic views from each pig.
	\textbf{d}, Closed-loop three-dimensional trajectories of the four skill-execution models (Zeroshot, ExVivo-HV, InVivo and P-VLA) during two in vivo Approach subtasks (trials 1 and 2), starting from approximately the same pose. Stars and circles mark start points and endpoints, respectively.
	\textbf{e}, Critical view of safety (CVS) assessment, showing predicted probabilities for incomplete dissection and endoscopic views of surgeon-assisted dissection to achieve CVS.
	\textbf{f}, Diagnosis of unintended tissue contact (collision), showing predicted probabilities and endoscopic views of autonomous instrument retraction and return to the normal state.
	\textbf{g}, Distribution of the 41 anomaly events by type across the three in vivo trials. Numbers indicate event counts.}
\label{fig:in_vivo_setup}
\label{fig:Anomaly}
\end{figure}

We finally deployed SharpSurg to perform the long-horizon cholecystectomy workflow autonomously in three live pigs, with one trial in each animal (Fig.~\ref{fig:in_vivo_setup}). All procedures were conducted with institutional animal care approval (Institutional Animal Care and Use Committee of Shanghai SafeWay Medicare Co., Ltd.), and none of the three animals had contributed data to model training, conformal calibration or offline testing. The experimental setup integrated the Toumai multi-arm robot, endoscope, wrist-camera-equipped instruments, low-level robot controller and SharpSurg control workstation (Fig.~\ref{fig:in_vivo_setup}a). 
During execution, our custom-built Surgeon Monitoring Client displayed the active procedure block, subtask progress, planning confidence and anomaly status in real time. 
In each trial, SharpSurg planned and executed the full sequence of 25 subtasks, from gallbladder grasping through clipping and cutting of the cystic duct and cystic artery, on breathing tissue. Operating in its highest autonomy mode (autonomously deciding when to proceed, recover or hand over control), SharpSurg requested targeted takeover by the surgeon only upon detecting an unmet CVS prerequisite or an unknown anomaly. Across these trials, we assessed full-workflow completion and execution time, closed-loop skill execution, and intraoperative anomaly management.

SharpSurg autonomously completed the cholecystectomy workflow in all three unseen pigs, achieving a 100\% animal-level success rate (3/3; Fig.~\ref{fig:in_vivo_setup}b,c and Supplementary Video~\ref{video:in_vivo}). Across the three trials, the system completed all 27 procedure blocks and 75 subtasks with 75 accurate transitions (75/75), including steps resumed after successful anomaly recovery. Mean autonomous execution times across the nine procedure blocks were 13.8~s for gallbladder grasping; 86.8, 60.2 and 57.1~s for the three cystic-duct clipping blocks and 48.8~s for duct cutting; and 56.9, 69.3 and 70.1~s for the three cystic-artery clipping blocks and 51.4~s for artery cutting (Fig.~\ref{fig:in_vivo_setup}b). Total autonomous execution time averaged 514.5~s (8.6~min) per animal, amounting to 621.5~s, 560.5~s and 361.4~s in trials 1, 2 and 3, respectively. In all three trials, endoscopic views confirmed clear anatomical progression from an intact, exposed cystic duct and cystic artery to secure clipping and complete transection of both structures with maintained haemostasis and no bile leakage (Fig.~\ref{fig:in_vivo_setup}c).

Closed-loop skill execution across two Approach subtasks (trials 1 and 2) showed that P-VLA produced the smoothest approach among the four policies (Zeroshot, ExVivo-HV, InVivo and P-VLA; Fig.~\ref{fig:in_vivo_setup}d). Before each evaluation, the instrument was reset to approximately the same starting pose. In both trials, Zeroshot remained confined to oscillations around the starting pose without advancing, and ExVivo-HV progressed partway before terminating short of the target structure.
Both InVivo and P-VLA reached the target structure; however, InVivo exhibited pronounced spatial jitter and irregular excursions along its path, whereas P-VLA followed a smooth trajectory, with a 3.1-fold lower root-mean-square acceleration (5.81 versus 18.11~mm\,s$^{-2}$) and a 3.3-fold lower mean jerk (7.64 versus 25.53~mm\,s$^{-3}$) across the two trials.
These observations are consistent with respiratory phase conditioning supplying the temporal progression of tissue motion that instantaneous observations alone cannot resolve, thereby reducing reactive jitter in closed-loop execution.

Anomaly management handled all 41 intraoperative anomaly events across the three trials (16, 14 and 11 events in trials 1--3), and the nominal surgical workflow resumed in every case (Fig.~\ref{fig:Anomaly}e--g, Extended Data Fig.~\ref{fig:ed_anomaly_diagnosis} and Supplementary Video~\ref{video:recovery}). 
Specifically, SharpSurg autonomously recovered from all 36 execution anomalies (32 progress stalls, two unintended tissue contacts and two grasp detachments), each with a median of 15.8~s, and requested targeted takeover by the surgeon for the remaining five events: three unmet CVS prerequisites and two camera occlusions that were rejected as unknown events~(Fig.~\ref{fig:Anomaly}g). Progress stalls, which accounted for 78\% of events, occurred mainly during the Approach subtasks. Representative workflows illustrate both response pathways~(Fig.~\ref{fig:Anomaly}e,f): when initial dissection was incomplete, the CVS classifier flagged the unmet prerequisite for surgeon-assisted dissection until the critical view was established~(Fig.~\ref{fig:Anomaly}e); when unintended tissue contact occurred during manipulation, the anomaly-diagnosis classifier identified the collision and triggered autonomous instrument retraction to restore the nominal state~(Fig.~\ref{fig:Anomaly}f).

\clearpage
\section*{Discussion}
Achieving autonomous long-horizon surgery in vivo is fundamentally more challenging than either image-guided navigation or ex vivo manipulation.
Whereas prior in vivo robotic systems largely addressed specialized navigation or task-specific interventions under constrained conditions\cite{Fagogenis2019HapticVision,Kuntz2023NeedleSteering,Saeidi2022STAR,Long2025Embodied,Mazza2026SupervisedMoE}, and recent hierarchical imitation learning (SRT-H) operated on static ex vivo specimens\cite{Kim2025SRTH}, laparoscopic cholecystectomy in living subjects requires sustained, contact-rich manipulation across variable anatomies and continuously deforming, breathing tissue---where uncalibrated decisions risk irreversible injury.
SharpSurg bridges this gap within a unified feedback architecture that couples an embodied foundation model with prior-guided task planning, respiratory-phase-conditioned skill execution and closed-loop anomaly management. 
Notably, whereas prior hierarchical approaches highlighted uncertainty quantification and in vivo adaptation to physiological motion as open prerequisites for clinical translation\cite{Kim2025SRTH}, SharpSurg operationalizes both through conformal-calibrated confidence and vision-based respiratory conditioning, completing 25-subtask workflows across unseen live pigs with less than 2\% in vivo training data.

Within the established six-level taxonomy of medical robotic autonomy\cite{Yang2017MedicalAutonomy}, SharpSurg's highest autonomy mode reaches an intermediate regime between Level 4 (high autonomy under continuous physician supervision) and Level 5 (full autonomy without human involvement). Unlike conventional Level 4 systems that rely on continuous human oversight to intercept execution errors, SharpSurg independently coordinates multi-step progression, adapts instrument motion to respiration and resolves routine execution anomalies autonomously, while proactively requesting targeted surgeon takeover only upon detecting unmet clinical prerequisites or unknown anomalies. This calibrated handover mechanism directly addresses a central challenge of higher autonomy: managing procedural risk as continuous human supervision recedes. At the same time, SharpSurg remains below Level 5, as current performance is bounded by reliance on demonstration data---albeit with high data efficiency requiring less than 2\% in vivo recordings---and validation on three animals and core clipping-and-cutting stages rather than entire operations or arbitrary unforeseen failures.

Looking ahead, integrating embodied foundation models with a trustworthy supervisory layer---unifying structural priors, calibrated planning criteria and closed-loop anomaly management---offers a scalable path to extend surgical autonomy across procedures. Because embodied foundation models acquire transferable manipulation skills while the supervisory layer enforces workflow structure and verifiable handover, adapting to new procedures may require only modest target-scene demonstrations. Future iterations could move beyond hand-encoded workflows by learning structural priors directly from surgical video and clinical data, alongside larger in vivo studies evaluating tissue healing and postoperative survival. Equally important, advancing surgical autonomy will continue to depend on the expertise of human surgeons: their clinical judgement in establishing anatomical prerequisites, curating demonstrations and managing complex edge cases will remain indispensable as autonomous systems offload repetitive manipulation and surgeons focus increasingly on high-level clinical decision-making.

\clearpage
\bibliography{references/AutoSurge}

\clearpage
\section*{Supplementary information}
Supplementary Table~\ref{tab:supp_taxonomy}: the surgical workflow taxonomy, comprising nine procedure blocks and 25 ordered subtasks. The table and its explanatory text form a separately paginated Supplementary Information PDF.

\newcounter{suppvideo}
\refstepcounter{suppvideo}\label{video:in_vivo}
\subsection*{Supplementary Video \thesuppvideo}
\textbf{System overview and long-horizon autonomous surgery in vivo.}
Overview of SharpSurg and its experimental setup, followed by autonomous execution of the cholecystectomy workflow in three live pigs. The video shows endoscopic views of gallbladder grasping, clip application and cutting of the cystic duct and cystic artery.

\refstepcounter{suppvideo}\label{video:ex_vivo}
\subsection*{Supplementary Video \thesuppvideo}
\textbf{Ex vivo experimental setup and long-horizon autonomous surgery.}
Overview of the ex vivo testing setup and autonomous execution of the cholecystectomy workflow on porcine gallbladder--liver specimens, including gallbladder grasping, clip application and cutting of the cystic duct and cystic artery.

\refstepcounter{suppvideo}\label{video:recovery}
\subsection*{Supplementary Video \thesuppvideo}
\textbf{Intraoperative anomaly management and recovery.}
Representative anomaly events during in vivo autonomous surgery, illustrating real-time diagnosis, response selection, autonomous recovery or targeted surgeon takeover, and resumption of the nominal surgical workflow.

\clearpage
\setcounter{figure}{0}
\renewcommand{\thefigure}{\arabic{figure}}
\renewcommand{\theHfigure}{ED.\arabic{figure}}
\captionsetup[figure]{name=Extended Data Fig.}

\section*{Extended Data figures}
\begin{figure}[!htbp]
\centering
\includegraphics[width=\textwidth,height=0.68\textheight,keepaspectratio]{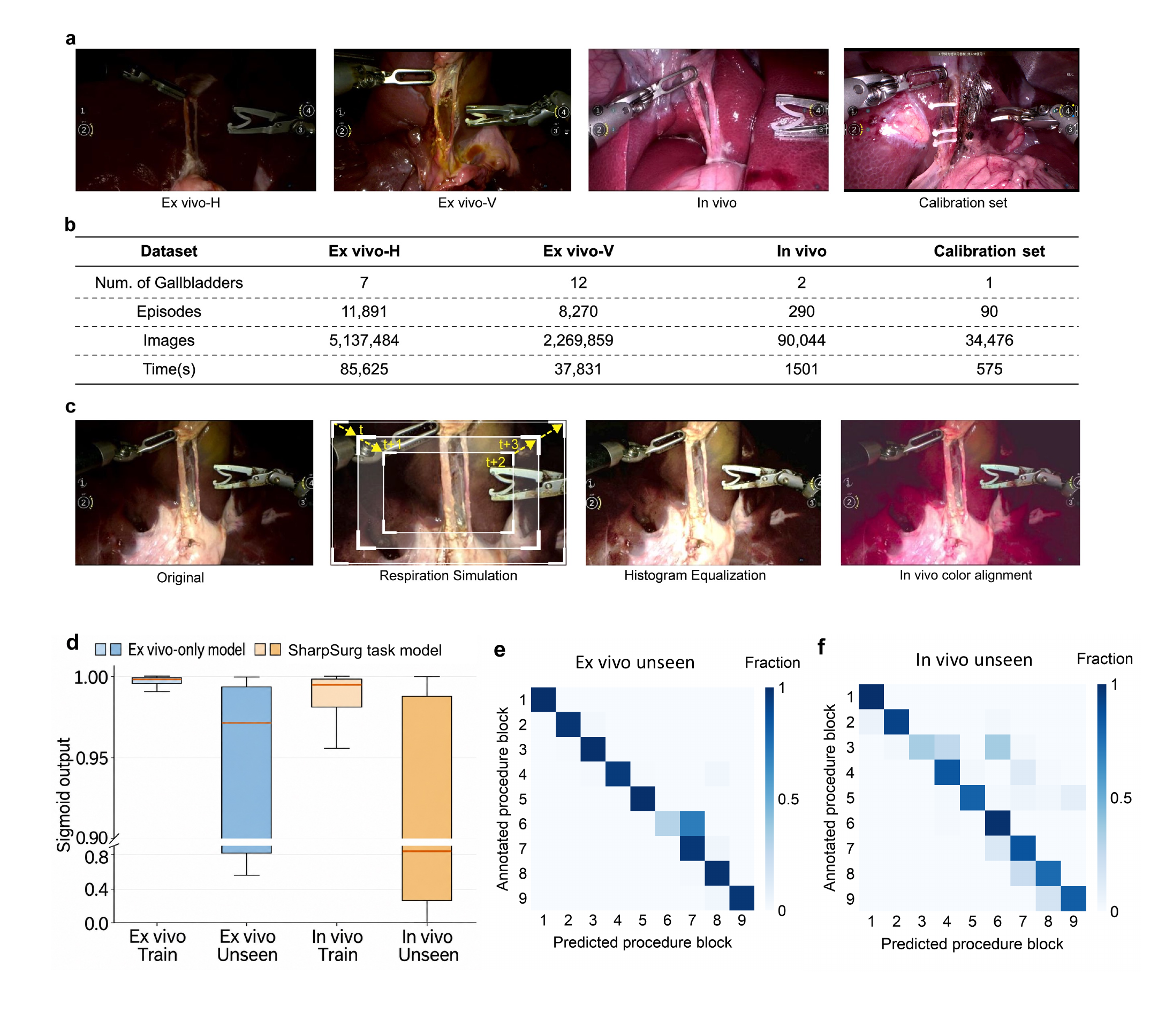}
\caption{\textbf{Surgical datasets, augmentations and cross-domain task recognition.}
\textbf{a}, Representative endoscopic views from the Ex vivo-H (horizontal specimens), Ex vivo-V (vertical specimens), in vivo and calibration datasets.
\textbf{b}, Dataset sizes and recording durations.
\textbf{c}, In vivo-targeted augmentations: respiration simulation, histogram equalization and in vivo colour alignment.
\textbf{d}, Sigmoid output distributions on training and unseen data for the ex vivo-only and SharpSurg task-recognition models.
\textbf{e,f}, Procedure-block confusion matrices on unseen ex vivo (\textbf{e}) and in vivo (\textbf{f}) data, normalized within each annotated block.}
\label{fig:ed_datasets}
\end{figure}

\clearpage
\begin{figure}[p]
\centering
\includegraphics[width=\textwidth,height=0.76\textheight,keepaspectratio]{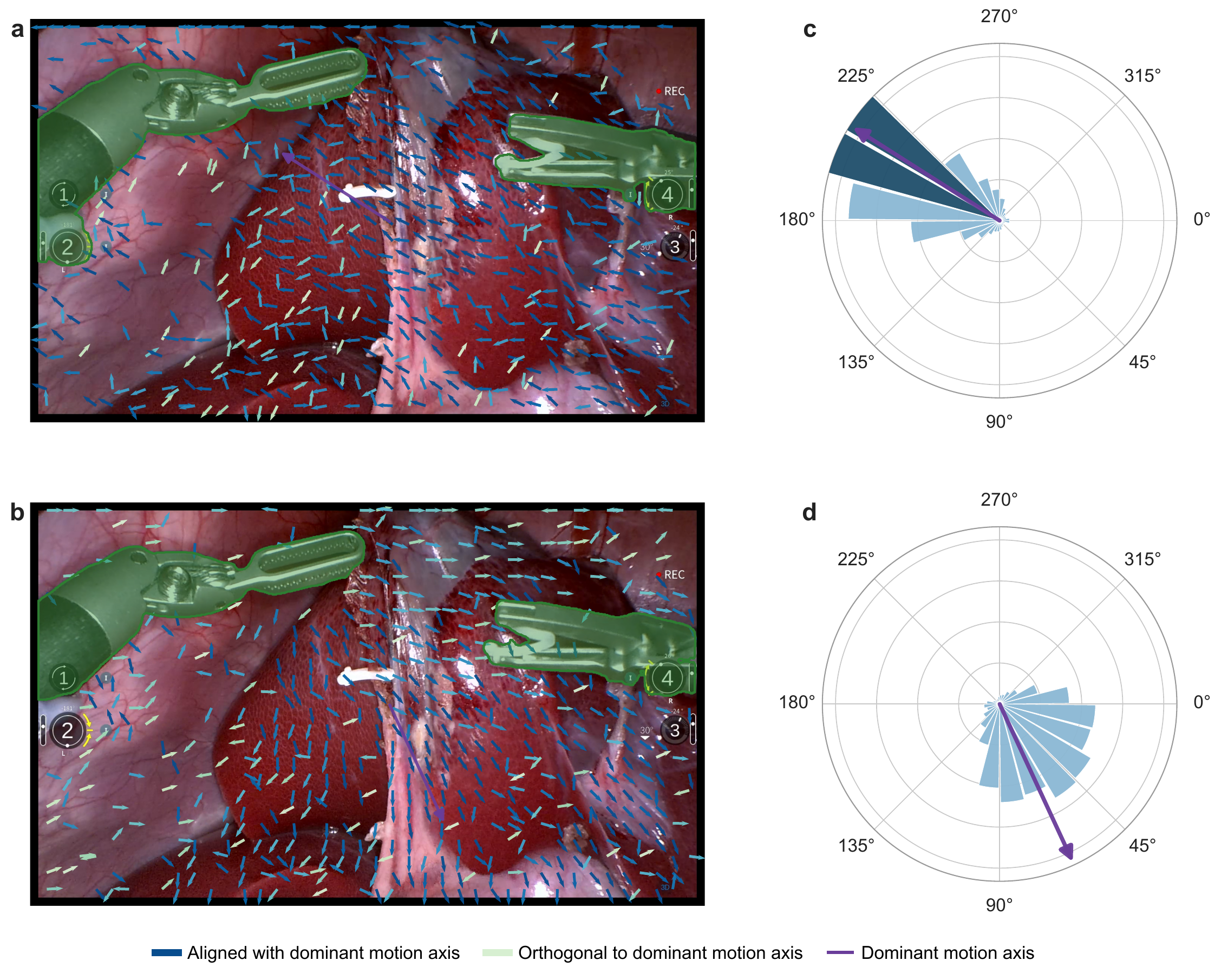}
\caption{\textbf{Respiratory phase estimation from dense optical flow.}
\textbf{a,b}, Tissue optical flow at two opposite respiratory states. Arrows show inter-frame tissue displacement, with length scaled to flow magnitude and colour scaled to alignment with the dominant motion axis. Green regions indicate instrument masks excluded from flow estimation; the purple arrow marks the dominant motion axis of each frame.
\textbf{c,d}, Polar histograms of flow direction for the frames in \textbf{a} and \textbf{b}, respectively. Bar height gives the proportion of valid tissue pixels in each angular bin. The dominant direction differs between the two states, consistent with opposite phases of the respiratory cycle.}
\label{fig:ed_optical_flow_phase}
\end{figure}

\clearpage
\begin{figure}[p]
\centering
\includegraphics[width=\textwidth,height=0.76\textheight,keepaspectratio]{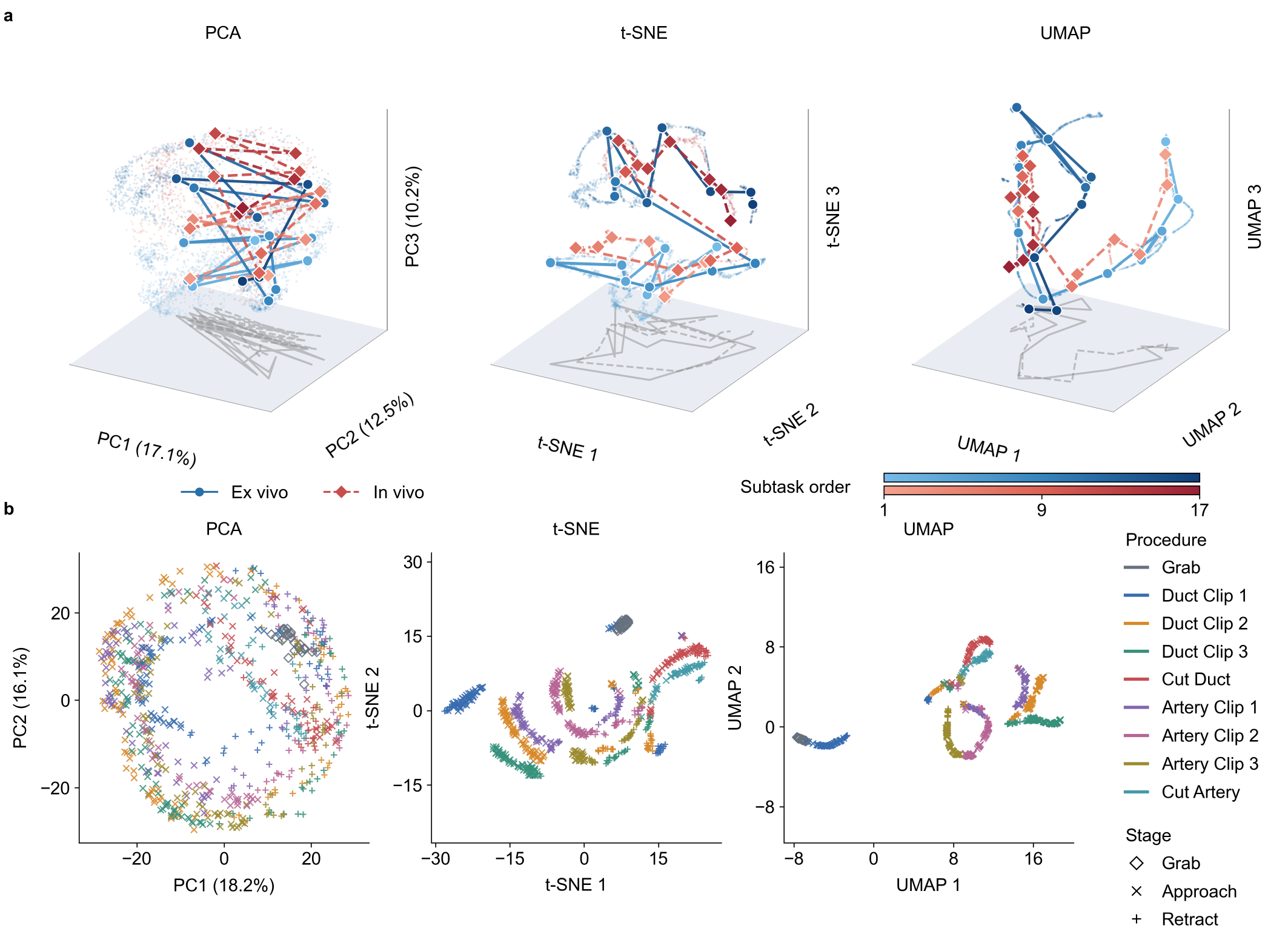}
\caption{\textbf{Task-recognition feature embeddings.}
\textbf{a}, Three-dimensional principal component analysis (PCA), t-distributed stochastic neighbour embedding (t-SNE) and uniform manifold approximation and projection (UMAP) of ex vivo (blue circles) and in vivo (red diamonds) workflow trajectories; colour intensity indicates subtask order.
\textbf{b}, Two-dimensional projections of unseen in vivo features using the same methods, coloured by procedure block, with symbols indicating Grab, Approach and Retract subtasks.}
\label{fig:ed_feature_embeddings}
\end{figure}

\clearpage
\begin{figure}[p]
\centering
\includegraphics[width=\textwidth,height=0.76\textheight,keepaspectratio]{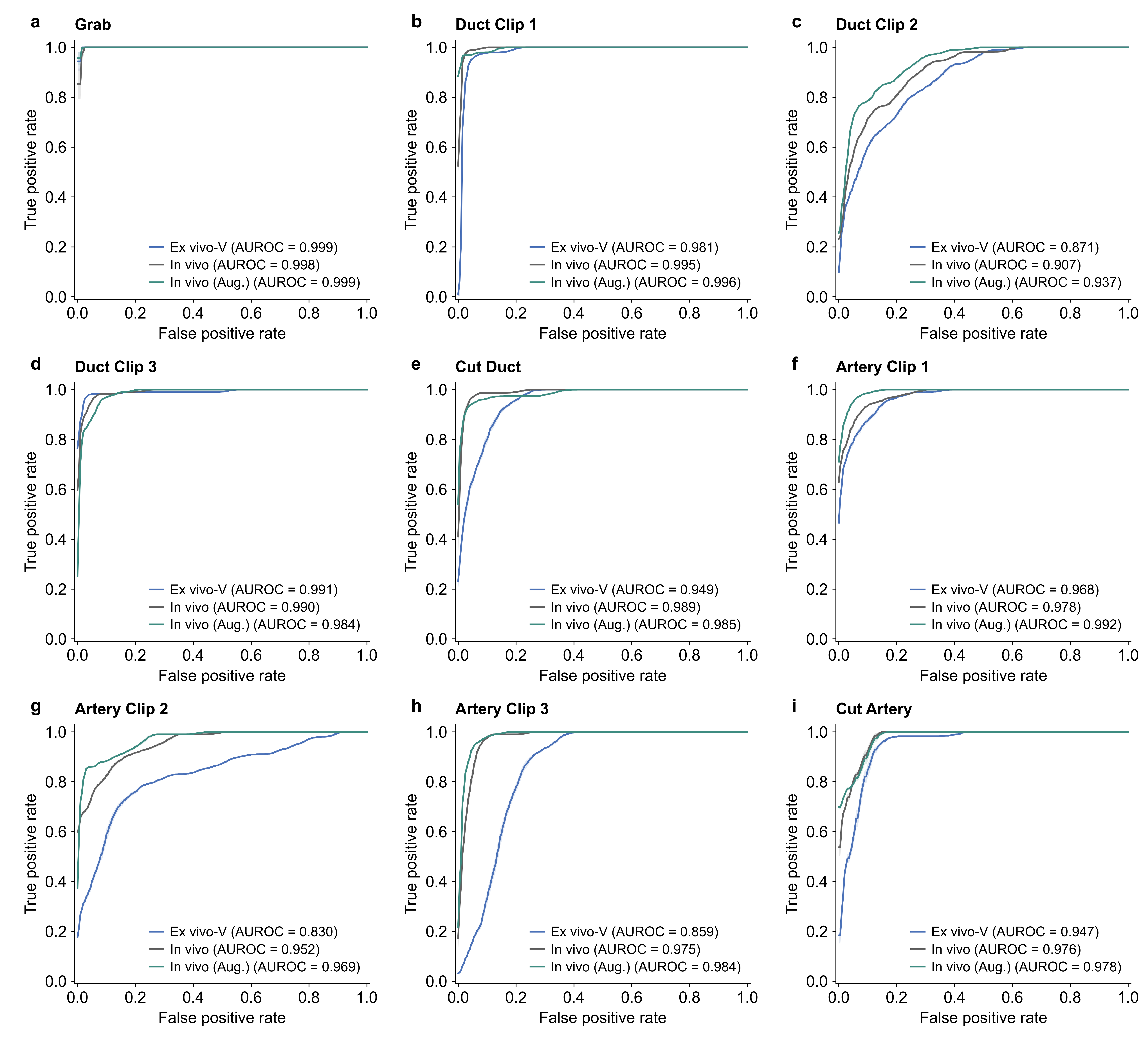}
\caption{\textbf{Receiver operating characteristic curves for procedure-block recognition.}
\textbf{a--i}, Gallbladder grasping, cystic duct clips 1--3, cystic duct cutting, cystic artery clips 1--3 and cystic artery cutting, respectively, comparing three task-recognition models (Ex vivo-V, In vivo and In vivo (Aug.)) on $n=713$ unseen in vivo four-frame windows. Curves, means over 30 negative-sampling seeds (3:1 negative-to-positive ratio); shading, pointwise 95\% Student's $t$ confidence intervals; legends, mean area under the ROC curve (AUROC). Aug., in vivo-targeted augmentations.}
\label{fig:ed_roc_procedures}
\end{figure}

\clearpage
\begin{figure}[p]
\centering
\includegraphics[width=\textwidth,height=0.76\textheight,keepaspectratio]{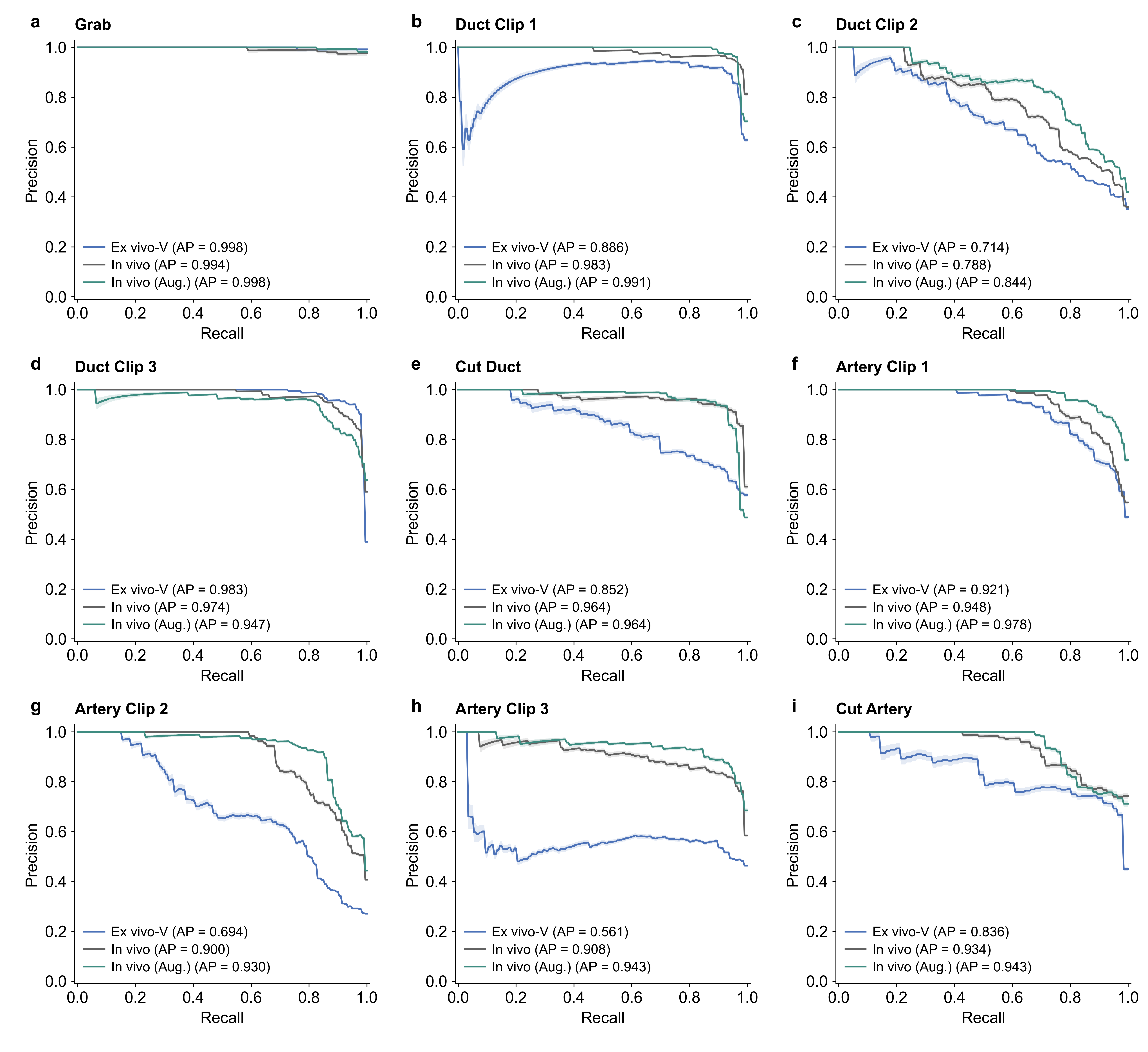}
\caption{\textbf{Precision--recall curves for procedure-block recognition.}
\textbf{a--i}, Gallbladder grasping, cystic duct clips 1--3, cystic duct cutting, cystic artery clips 1--3 and cystic artery cutting, respectively. Models and evaluation settings are as in Extended Data Fig.~\ref{fig:ed_roc_procedures}. Curves, means over 30 negative-sampling seeds; shading, pointwise 95\% Student's $t$ confidence intervals; legends, mean average precision (AP).}
\label{fig:ed_prc_procedures}
\end{figure}

\clearpage
\begin{figure}[p]
\centering
\includegraphics[width=\textwidth,height=0.76\textheight,keepaspectratio]{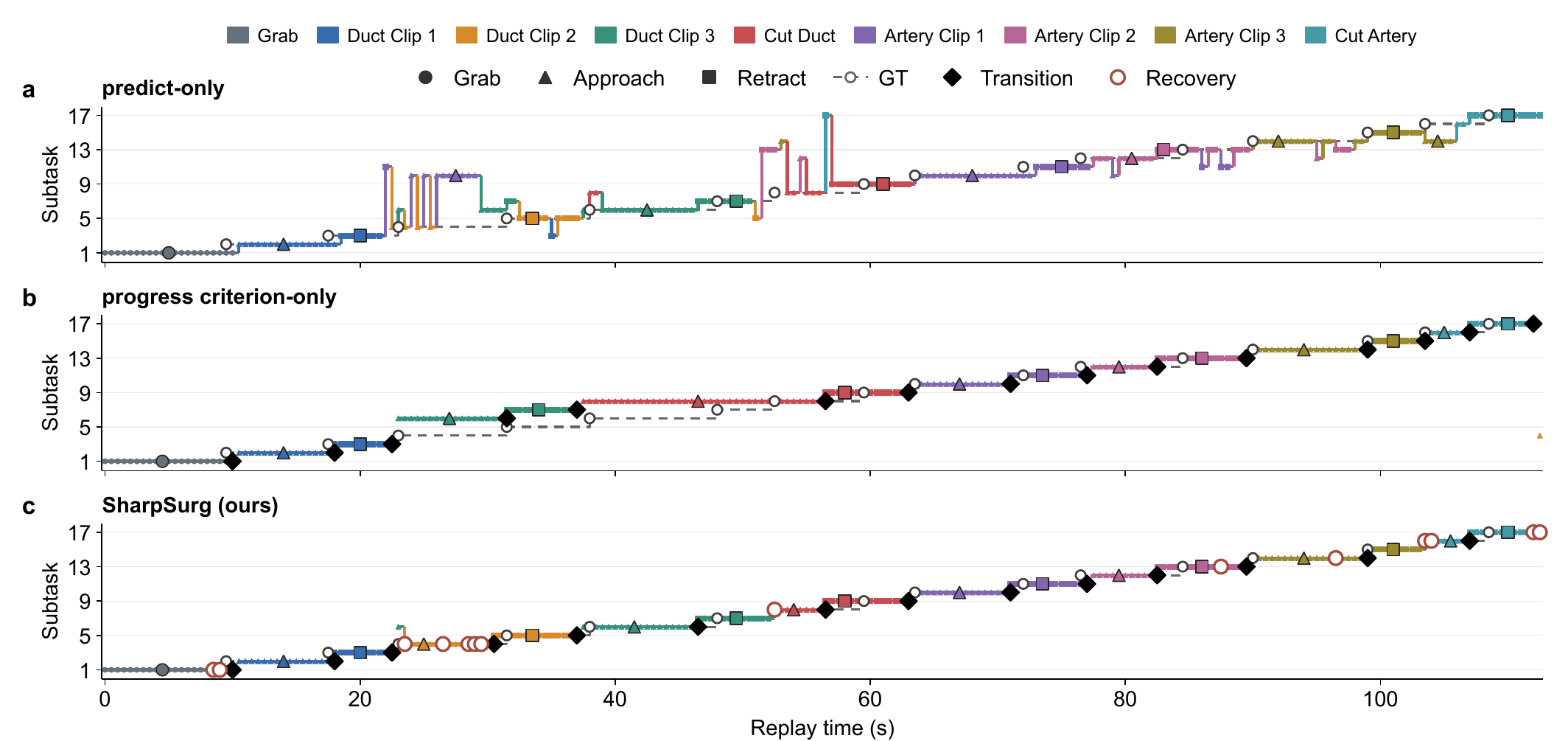}
\caption{\textbf{Subtask sequences under different transition rules.}
\textbf{a--c}, Prediction-only (\textbf{a}), progress-criterion-only (\textbf{b}) and SharpSurg (\textbf{c}; combining the confidence and progress criteria with recovery) evaluated on the same nine-block in vivo workflow replay from an unseen live pig. Colours indicate procedure blocks; symbols indicate Grab, Approach and Retract subtasks; dashed lines, ground truth (GT); black diamonds, transitions; red open circles, recovery events.}
\label{fig:ed_transition_rules}
\end{figure}

\clearpage
\begin{figure}[p]
\centering
\includegraphics[width=\textwidth,height=0.76\textheight,keepaspectratio]{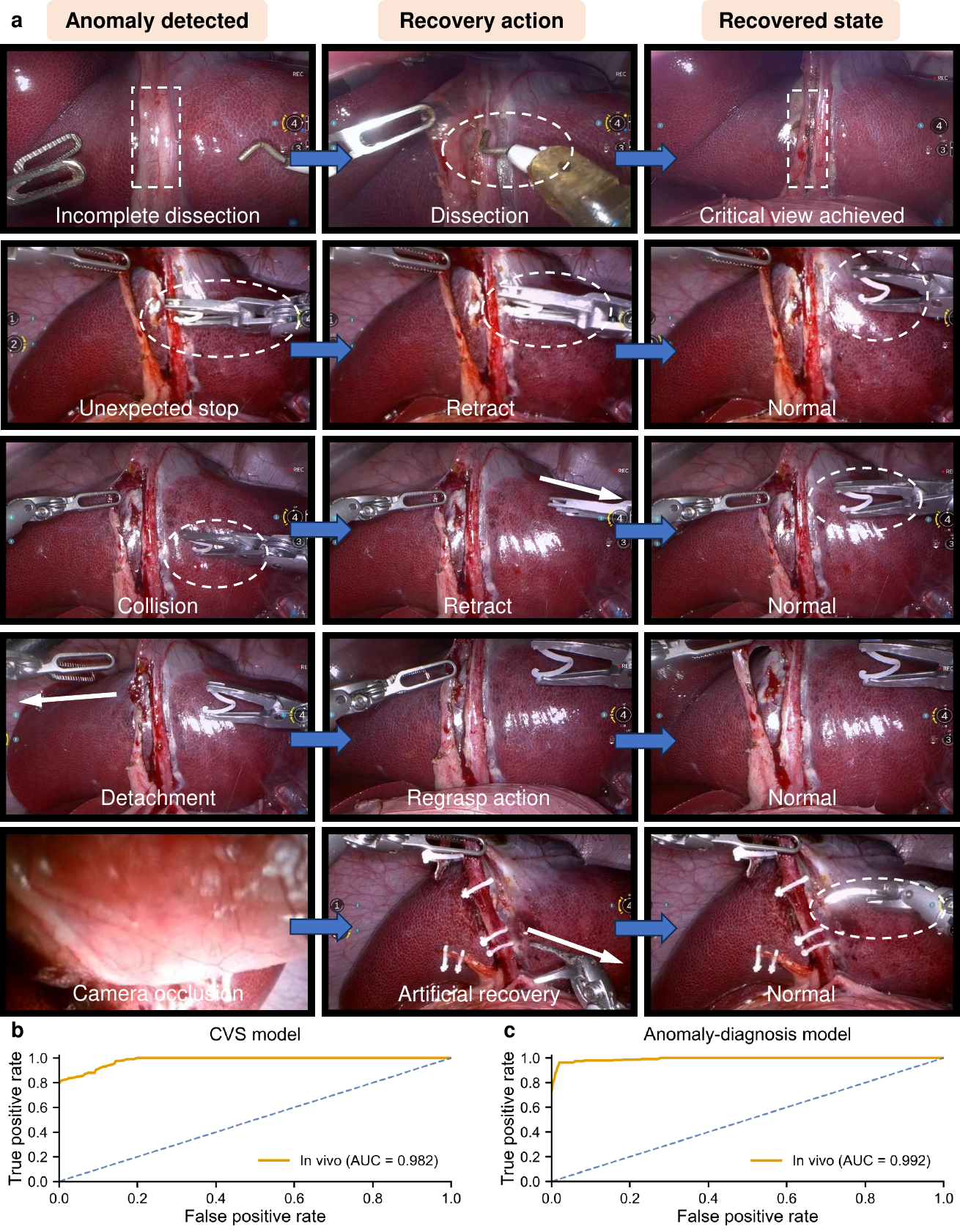}
\caption{\textbf{Anomaly identification and recovery in vivo.}
\textbf{a}, Representative anomaly events across five scenarios. Each row shows the detected anomaly, the recovery action and the recovered state; arrows indicate progression from interruption to resumption of nominal execution.
\textbf{b,c}, Receiver operating characteristic curves of the CVS model (\textbf{b}) and the anomaly-diagnosis model (\textbf{c}) on held-out in vivo data. Dashed lines indicate chance performance; legends report the area under the receiver operating characteristic curve (AUROC).}
\label{fig:ed_anomaly_diagnosis}
\end{figure}

\clearpage
\renewcommand{\thepage}{S\arabic{page}}
\renewcommand{\theHtable}{S\arabic{table}}
\setcounter{page}{1}
\setcounter{table}{0}
\renewcommand{\thetable}{\arabic{table}}
\captionsetup[table]{name=Supplementary Table}
\begin{center}
{\Large\bfseries Supplementary Information\par}
\vspace{0.6em}
{\bfseries\scititle\par}
\end{center}

\subsection*{Surgical workflow taxonomy}
The workflow begins after confirmation of the critical view of safety and comprises 25 subtasks grouped into nine procedure blocks (Supplementary Table~\ref{tab:supp_taxonomy}). Numbers in parentheses denote the sequential execution order across the gallbladder-grasping, cystic-duct and cystic-artery stages.

\begin{table}[!htbp]
\centering
\caption{\textbf{Workflow taxonomy for autonomous surgery.}
Each row defines one procedure block as an ordered sequence of skills (subtask IDs in parentheses). Grab denotes gallbladder grasping; Apply denotes clip application. Guided by the workflow structural priors, the task-recognition model tracks the 17 Grab, Approach and Retract subtasks, whereas Apply and Cut are executed directly upon completion of the preceding Approach subtask. The workflow concludes after retraction following cystic artery cutting.}
\label{tab:supp_taxonomy}
\small
\renewcommand{\arraystretch}{1.3}
\setlength{\tabcolsep}{5pt}
\begin{tabular}{p{0.08\textwidth} p{0.32\textwidth} p{0.50\textwidth}}
\hline
\textbf{Block ID} & \textbf{Procedure block} & \textbf{Ordered skills (subtask ID)} \\
\hline
1 & Gallbladder grasping & Grab (1) \\
2 & Cystic duct: clip 1 & Approach (2), Apply (3), Retract (4) \\
3 & Cystic duct: clip 2 & Approach (5), Apply (6), Retract (7) \\
4 & Cystic duct: clip 3 & Approach (8), Apply (9), Retract (10) \\
5 & Cystic duct: cutting & Approach (11), Cut (12), Retract (13) \\
6 & Cystic artery: clip 1 & Approach (14), Apply (15), Retract (16) \\
7 & Cystic artery: clip 2 & Approach (17), Apply (18), Retract (19) \\
8 & Cystic artery: clip 3 & Approach (20), Apply (21), Retract (22) \\
9 & Cystic artery: cutting & Approach (23), Cut (24), Retract (25) \\
\hline
\end{tabular}
\end{table}

\end{document}